\pdfoutput=1
\documentclass[10pt]{article}
\usepackage[preprint]{tmlr}

\usepackage{amsmath,amssymb}
\usepackage{graphicx}
\usepackage{float}
\usepackage{booktabs}
\usepackage{rotating}
\usepackage[table]{xcolor}
\usepackage[font=small]{caption}
\usepackage{url}
\usepackage[colorlinks=true,linkcolor=blue!50!black,citecolor=blue!50!black,urlcolor=blue!50!black]{hyperref}

\let\origparagraph\paragraph
\renewcommand{\paragraph}[1]{\origparagraph{#1.}}

\title{\raggedright\hyphenpenalty=10000 Wand3D: Arm-as-Wand Calibration and Canonical 3D Lifting for Camera-Transferable Robot Manipulation}

\author{\name Cheng Niu \\
      \addr Department of Electrical \& Computer Engineering, Texas A\&M University, College Station, TX, USA \\
      \addr \texttt{chengniu@tamu.edu}
      \AND
      \name Sheng-Jen Hsieh \\
      \addr Engineering Technology and Industrial Distribution, Texas A\&M University, College Station, TX, USA}

\begin{document}

\maketitle

\begin{abstract}
We study how to reuse a trained manipulation policy after its external camera
is moved, without target-view demonstrations or fine-tuning. Such moves are
common when workstations are reconfigured and can sharply reduce policy
success even though the task remains unchanged. We propose \textbf{Wand3D},
in which the robot locates the camera itself through a short, task-independent
arm sweep. Using the recovered pose, Wand3D aligns and fuses external and
wrist observations in a canonical robot-frame grid, whose locations retain
the same physical meaning across camera placements. This representation
enables the trained policy to operate with unchanged parameters. In simulation
on five RLBench tasks and 40 unseen camera placements, half outside the
training range, Wand3D achieves $72.8\%$ average closed-loop success, 17.6
percentage points above the strongest baseline, which receives the same
estimated poses. Average success is only 0.7 points lower outside the
training range. Replacing the estimated poses with ground truth changes
average success by less than two points in either camera set.
\end{abstract}

\noindent\textbf{Keywords:} Robot manipulation, Imitation learning, Camera
calibration, Viewpoint generalization, 3D representation, Multi-view fusion

\begin{figure}[h]
\centering
\includegraphics[width=\linewidth]{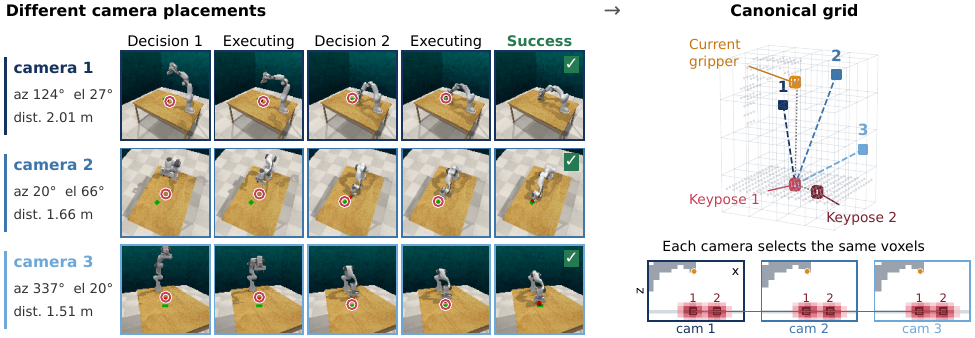}
\caption{The same Wand3D policy pushes a block to its target from three unseen
camera placements (az: azimuth, el: elevation, dist.: distance), using camera
poses estimated by the arm sweep. Red rings mark the keypose predicted at each
of the two decisions. The three cameras view the scene from very different
directions, yet all three select the same voxel of the canonical grid at both
decisions (right; gray: predicted occupancy, orange: current gripper).}
\label{fig:teaser}
\end{figure}

\section{Introduction}
\label{sec:introduction}

Vision-based manipulation policies are trained with cameras at fixed
positions, but in practice these cameras are often moved, for example when a
workstation is reconfigured. A $15^{\circ}$ change in the external camera
viewpoint can reduce a policy's success rate from 65.3\% to
6.3\% \citep{camvla2026}. Since the
robot and the task are unchanged, we study how to keep using a trained policy
at a new camera placement, without collecting new demonstrations or
fine-tuning.

Reusing a policy in this way raises two questions. First, \emph{where is the
camera?} The extrinsics used in training no longer apply, so the geometric
relation between the new images and the robot frame must be recovered.
Second, \emph{where does each part of the workspace appear in the new image?}
The same object may now appear at different pixels while its position in the
workspace is unchanged, and the policy must read each workspace location from
the right pixels to act in world coordinates. Prior work has studied the two
questions separately. Geometric policies such as
PerAct \citep{shridhar2022peract}, RVT-2 \citep{goyal2024rvt2}, and
RoboUniView \citep{liu2024robouniview} use camera geometry to organize
observations in a common spatial frame, but take the camera pose as an input.
Markerless robot-camera calibration \citep{lee2020dream,lu2024ctrnetx}
recovers this pose from observations of the robot, but is mostly evaluated by
pose accuracy.

The robot itself provides a reference for both questions: the geometric
reference for locating the camera and the spatial reference for interpreting
its observations. Forward kinematics gives the 3-D positions of points on the
arm, so the arm can serve as a moving calibration target, much like the wand
used to calibrate motion-capture cameras. Manipulation actions, in turn, are
specified in the robot's workspace, which makes this space a natural place to
represent visual observations. Arm-as-wand calibration and the canonical grid
therefore share one reference frame.

Building on this idea, we propose \textbf{Wand3D}. As Figure~\ref{fig:teaser}
shows, from three very different camera placements, the same policy selects
the same voxel of the canonical grid and completes the task. To achieve this,
Wand3D estimates the pose of a moved camera
from a short arm sweep, projects each grid location into the external and
wrist images, and fuses the sampled features at that location. After the
camera moves, each voxel therefore still represents the same physical
location, so the policy can keep working with the same parameters.

We evaluate Wand3D in simulation on five RLBench
tasks \citep{james2020rlbench} with 40 unseen camera placements, 20 of them
outside the training range. Wand3D achieves an average closed-loop success
rate of 72.8\%, 17.6 percentage points above the strongest baseline, which
receives the same estimated camera poses. Its average success drops by only
0.7 points outside the training range. Replacing the estimated poses with
ground truth changes average success by less than two points in either camera
set, so the pose recovered by the robot is accurate enough for control. Within
the training range, removing
geometric projection reduces average success by 32.0 points. Outside it, the
dual-view policy still outperforms the wrist-only variant by 19.3 points, so
the external view remains useful there.

To summarize, we show that the robot itself can keep a trained policy usable
after its external camera is moved. Wand3D substantially outperforms existing
policies on unseen camera placements, including those outside the training
range, and we provide a common protocol for comparing policies under camera
relocation. The code and the 40 test cameras will be released upon
publication.

\section{Related Work}
\label{sec:related-work}

\paragraph{Viewpoint robustness in policy learning}
Many methods make a policy tolerate viewpoint changes without modeling the
camera. The most direct is to train on more viewpoints: view-synthesis methods
render new views of the demonstrations and reuse the original action labels
\citep{tian2024vista,chen2024roviaug,shi2025nvspolicy}; rendering errors can
shift the apparent gripper pose or contact region, so a plausible view may
carry a wrong label. Representation learning suppresses the viewpoint
through visual pretraining \citep{nair2022r3m}, multi-view masked
reconstruction \citep{seo2023mvwm}, or alignment of latent actions across
views \citep{jeong2026vila,lee2025vipila}, and multi-view policies fuse
third-person and wrist cameras \citep{jangir2022lookcloser} or distill a
multi-camera teacher into a single-camera student
\citep{acar2024distillation}. Camera-conditioned policies give the network the
camera parameters, as per-pixel Pl\"ucker rays \citep{plucker2025camera} or
through a predicted hand-eye transform \citep{camvla2026}, and must learn from
demonstrations how these parameters relate to image geometry. Test-time
methods adapt the encoder \citep{yang2023movie}, optimize actions through a
world model \citep{wang2026mvista4d}, or warp observations toward a training
view \citep{anycamvla2026} after deployment. In all of these, the network
learns or adapts the mapping from image to workspace itself, and its
robustness either depends on the viewpoints covered in training or requires
additional computation at deployment. Wand3D instead derives this mapping from
the camera geometry.

\paragraph{Geometric representations for manipulation}
Geometric policies organize observations in the robot's workspace, so their
downstream networks do not depend on the viewpoint once the observations are
registered. PerAct \citep{shridhar2022peract}, RVT \citep{goyal2023rvt},
RVT-2 \citep{goyal2024rvt2}, and Act3D \citep{gervet2023act3d} back-project
RGB-D observations into voxels, point clouds, or feature fields; Adapt3R
\citep{wilcox2025adapt3r} pools such features for transfer across cameras and
embodiments, and other scene representations use Gaussian splatting or
distilled feature fields \citep{ji2024graspsplats,yan2024dnact}. These methods
need depth in addition to the camera pose. Without depth, image features can
be placed in 3-D by projecting 3-D locations into the image. Simple-BEV
\citep{harley2023simplebev} samples features bilinearly at the projected
points, RoboUniView \citep{liu2024robouniview} uses projection-guided
deformable attention to unify multiple cameras for manipulation, and OmniD
\citep{mao2025omnid} and VolumeDP \citep{zhou2026volumedp} feed
bird's-eye-view and volumetric features to diffusion policies. All of these
take the camera pose as an input, so after a camera move they still depend on
a separate calibration step. Wand3D uses the same kind of projection but
recovers the camera pose itself.

\paragraph{Markerless robot--camera calibration}
Markerless calibration recovers the camera pose from images of the robot.
DREAM \citep{lee2020dream} detects robot keypoints with a synthetically
trained network and solves PnP against forward kinematics; aggregating several
frames improves its estimates. CtRNet-X \citep{lu2024ctrnetx} also estimates
the camera-to-robot pose without markers. These methods are evaluated mainly
by pose accuracy, which does not show whether the pose is accurate enough for
closed-loop control. Wand3D calibrates in this way and evaluates the recovered
pose by task success.

\paragraph{Evaluating robustness to camera changes}
Benchmarks such as The Colosseum \citep{pumacay2024colosseum} and LIBERO-Plus
\citep{fei2026liberoplus} include camera viewpoint among their perturbation
factors and evaluate each model with its native inputs. We instead give all
methods that use a camera pose the same estimated poses, and report cameras
outside the training range separately.

\section{Problem Setting}
\label{sec:problem-setting}

We consider a robot arm that performs a manipulation task using an external
RGB camera, a wrist-mounted RGB camera, and its proprioceptive state. At step
$t$, the policy observes
\begin{equation}
o_t^c=\left(I_t^{\mathrm{ext},c},\,I_t^{\mathrm{wrist}},\,q_t\right),
\label{eq:observation}
\end{equation}
where $I_t^{\mathrm{ext},c}$ is the image from external camera $c$,
$I_t^{\mathrm{wrist}}$ is the wrist image, and $q_t$ is the 17-D robot state.
It predicts an absolute end-effector keypose in the robot's world frame,
\begin{equation}
\widehat a_t=\pi_\theta(o_t^c)=(\widehat x_t,\widehat r_t,\widehat g_t),
\label{eq:task-setting}
\end{equation}
consisting of a position $\widehat x_t\in\mathbb{R}^3$, a unit quaternion
$\widehat r_t$, and a gripper command $\widehat g_t$. A motion planner moves
the arm to each predicted keypose, and the policy then observes the new state.

\begin{figure}[t]
    \centering
    \includegraphics[width=\linewidth]{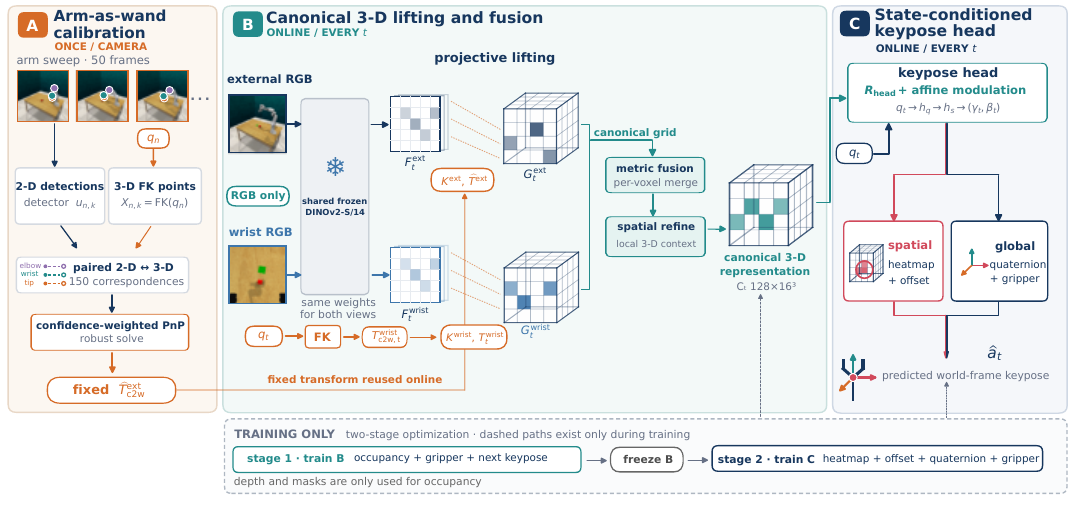}
    \caption{Wand3D: (A) arm-as-wand calibration estimates external-camera pose;
    (B) projective lifting and fusion form a canonical 3-D representation;
    (C) a state-conditioned keypose head predicts world-frame
    keyposes. The representation is trained first, then frozen for policy training.
    FK: forward kinematics.}
    \label{fig:method-overview}
\end{figure}

The policy is trained on demonstrations recorded with external cameras drawn
from a training distribution $\mathcal{C}_{\mathrm{train}}$ and deployed with
a camera $c$ placed elsewhere, within the range of $\mathcal{C}_{\mathrm{train}}$
or outside it. Only the observation depends on $c$; the robot, the task, and
the world-frame action space stay fixed. Deployment uses no new demonstrations, no
fine-tuning, and no sensed depth. The intrinsics of both
cameras are known, and the wrist-camera pose follows from forward kinematics.
The pose of the external camera is unknown, but the robot may first perform a
short, task-independent arm motion in front of it.

\section{Proposed Method}
\label{sec:proposed-method}

Wand3D implements the policy of Eq.~\eqref{eq:task-setting} with three
modules (Figure~\ref{fig:method-overview}), which follow the two questions of
Section~\ref{sec:introduction}. Module A finds where the external camera is,
estimating its pose from a short arm sweep. Module B finds where each part of
the workspace appears in the images, projecting a canonical grid into both
views and fusing the sampled features into a canonical 3-D representation.
Module C predicts the keypose in the robot frame from this representation and
the robot state. The external pose is estimated once per camera placement and
reused for every task, while the wrist pose follows from forward kinematics at
every step. Camera
poses enter only Module B, where they determine the projection of the grid
into each image; the learned parameters of Modules B and C are the same for
every camera.

\subsection{Module A: Arm-as-Wand Calibration}
\label{sec:module-a}

\begin{figure}[ht]
    \centering
    \includegraphics[width=\linewidth]{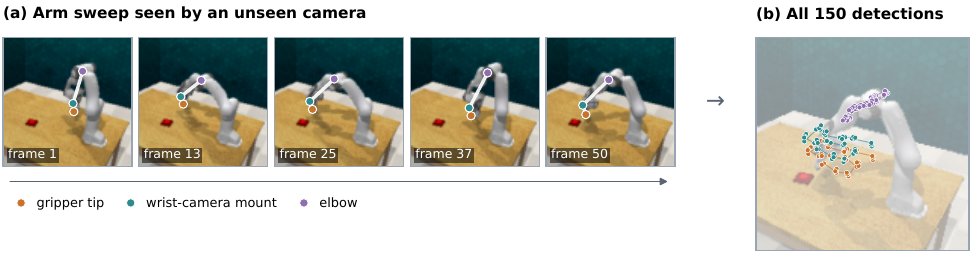}
    \caption{Arm sweep seen by an unseen camera. \textbf{(a)} Five of the 50
    frames with their detected keypoints. \textbf{(b)} All 150 detections used
    in the pose solve.}
    \label{fig:arm-as-wand}
\end{figure}

Module A estimates the external-camera pose from a 50-frame arm sweep. A
detector supplies 2-D locations for three robot keypoints, and forward
kinematics supplies their 3-D world coordinates. The resulting 150
correspondences (Figure~\ref{fig:arm-as-wand}b) require no external marker
or task demonstration.

\paragraph{Calibration sweep}
The sweep is a fixed scripted motion that depends on neither the task nor the
camera. Its trajectory follows a serpentine ordering over a designed
$6\times5\times3$ grid of 90 tool-center-point (TCP) positions. At each
position, the TCP is held fixed while the gripper rotates about its local
$z$-axis by $-45^{\circ}$, $-15^{\circ}$, $15^{\circ}$, and $45^{\circ}$.
Deployment records the first $N=50$ frames, which cover 13 of the
designed positions. The same motion is executed in front of every camera
(Figure~\ref{fig:arm-as-wand}a).

\paragraph{Self-labeled keypoint detector}
The detector locates three keypoints spread along the arm: the gripper tip,
the wrist-camera mount, and the elbow. Their separation gives three
well-spaced correspondences per frame. A heatmap head on frozen DINOv2
features \citep{oquab2024dinov2} predicts one heatmap per keypoint, and
spatial soft-argmax returns continuous image coordinates together with a
confidence. Training labels are generated by projecting the forward-kinematic
positions of the keypoints into sweep images from cameras with known poses,
so no image is annotated by hand. The detector is trained once, offline, on
sweep frames from 224 cameras and validated on 32 others ($16{,}384$ frames
in total, none from a test camera) and then applied unchanged to every
deployment camera. Appendix~\ref{app:calibration} lists the training
details.

\paragraph{Robust pose solve}
For sweep frame $n$ and keypoint $k$, the detector supplies an image location
$u_{n,k}$, and forward kinematics gives the world point $X_{n,k}$.
Detection confidences are floored at $10^{-4}$ and normalized to unit mean
to obtain weights $w_{n,k}$. For camera-to-world rotation $R$ and
translation $t$, write $T=(R,t)\in SE(3)$. With known intrinsics
$K^{\mathrm{ext}}\in\mathbb{R}^{3\times3}$, define the reprojection residual
$r_{n,k}(T)=u_{n,k}-\operatorname{proj}
\!\left(K^{\mathrm{ext}}R^{\mathsf T}(X_{n,k}-t)\right)$.
The camera-to-world transform is estimated by a single robust PnP solve:
\begin{equation}
\widehat{T}^{\mathrm{ext}}_{\mathrm{c2w}}
=\arg\min_T\sum_{n,k}\sum_{d=1}^{2}
\rho_\delta\!\left(\sqrt{w_{n,k}}\,[r_{n,k}(T)]_d\right)
+\mathcal{L}_{\mathrm{front}}(T),
\label{eq:wand-pnp}
\end{equation}
where $\operatorname{proj}$ performs perspective division. Huber loss $\rho_\delta$ uses scale $\delta=4$ on each
confidence-weighted pixel residual component; $\mathcal{L}_{\mathrm{front}}$
applies the same loss to scaled depth violations, keeping points in front
of the camera. The direct linear transform (DLT) provides one initialization from a confidence-sampled
75\% subset, with all-point fallback. A single nonlinear refinement then
uses all 150 correspondences.

\subsection{Module B: Canonical 3-D Lifting and Fusion}
\label{sec:module-b}

Module B organizes both images around a canonical grid fixed in the robot
frame. The camera poses determine where in each image a voxel samples its
features, while the grid defines the physical location it represents; the
features may still vary with visibility and occlusion.

\paragraph{Per-view projective lifting}
For each view $v\in\{\mathrm{ext},\mathrm{wrist}\}$, a frozen DINOv2-S/14
encoder maps the RGB observation to
$F_t^v\in\mathbb{R}^{384\times16\times16}$. The canonical grid has $16^3$
voxel centers $\{X_j\}_{j=1}^{4096}$ over the world-frame box
$x\in[-0.2,0.8]$, $y\in[-0.45,0.45]$, and $z\in[0.6,1.65]$~m, giving voxel
sizes of $6.25$, $5.625$, and $6.5625$~cm. PickAndLift uses
$y\in[-0.525,0.525]$~m, so its $y$-voxel size is also $6.5625$~cm. The box
is fixed before training and does not depend on the camera. Let
$T^v_{\mathrm{c2w}}=(R_v,t_v)$ map camera coordinates to world
coordinates; the wrist pose follows from forward kinematics and the fixed
camera mounting. Each voxel center is transformed into the camera frame and
projected into the image:
\begin{equation}
x_j^v=R_v^{\mathsf T}(X_j-t_v),
\qquad
z_j^v=[x_j^v]_3,
\qquad
u_j^v=\operatorname{proj}(K^v x_j^v).
\label{eq:voxel-projection}
\end{equation}
Let $\Omega_v$ be the image domain. The geometric channels are
\begin{equation}
\begin{split}
d_j^v&=\operatorname{clip}\!\left(z_j^v/(2.5\,\mathrm{m}),-4,4\right),\\
\ell_j^v&=\frac{X_j-t_v}{\|X_j-t_v\|_2},\\
m_j^v&=\mathbf{1}\!\left[z_j^v>0\ \land\ u_j^v\in\Omega_v\right].
\end{split}
\label{eq:geometric-channels}
\end{equation}
We bilinearly sample $F_t^v$ at $u_j^v$ and attach these quantities to voxel
$j$:
\begin{equation}
g_{t,j}^v=
\left[
 m_j^v\,\operatorname{bilinear}(F_t^v,u_j^v),
 d_j^v,
 \ell_j^v,
 m_j^v
\right]\in\mathbb{R}^{389}.
\label{eq:projective-feature}
\end{equation}
Stacking gives $G_t^v\in\mathbb{R}^{389\times16\times16\times16}$.

\paragraph{Metric-space fusion and refinement}
The two volumes index the same world-frame voxels and are concatenated at each
location:
$G_t=[G_t^{\mathrm{ext}};G_t^{\mathrm{wrist}}]
\in\mathbb{R}^{778\times16\times16\times16}$. Two $1\times1\times1$
convolutions reduce the channel dimension to 128, and two 3-D residual blocks
exchange information between neighboring voxels, giving the canonical 3-D
representation
\begin{equation}
C_t=R_{\mathrm{3D}}\!\left(A_{1\times1\times1}(G_t)\right)
\in\mathbb{R}^{128\times16\times16\times16}.
\label{eq:metric-fusion}
\end{equation}
During representation learning, three $1\times1\times1$ heads read $C_t$ for
scene occupancy, the current gripper location, and the next expert keypose:
\begin{equation}
\mathcal{L}_{\mathrm{repr}}
=\mathcal{L}_{\mathrm{occ}}
+0.5\mathcal{L}_{\mathrm{grip}}
+0.5\mathcal{L}_{\mathrm{next}}.
\label{eq:representation-loss}
\end{equation}
The occupancy term is binary cross-entropy with positive-class weight
$\min(N_-/\max(N_+,1),50)$. The gripper term is MSE between the sigmoid output
and a Gaussian heatmap, evaluated on relevant voxels: occupied voxels (from depth) and
those near the current gripper or next keypose, dilated by one voxel. The next-pose
term is cross-entropy between the spatial softmax and the normalized Gaussian
target heatmap. Both heatmaps use a one-voxel standard deviation. The
occupancy term is optional. Simulator depth and masks are used during training
only, for the occupancy targets and the occupied voxels, and the other targets come from kinematics and expert
demonstrations.

\subsection{Module C: State-Conditioned Keypose Head}
\label{sec:module-c}

The 17-D state $q_t$ concatenates seven joint angles (rad), the world-frame
TCP position (3, m) and quaternion (4, $xyzw$), gripper-open indicator (1),
and two finger-joint positions (m), without additional normalization.
After freezing Module B, a 3-D residual block $R_{\mathrm{head}}$ and two MLPs
$h_q$ and $h_s$ map $C_t$ and $q_t$ to
\begin{equation}
\begin{aligned}
C_t'&=R_{\mathrm{head}}(C_t), & s_t&=h_q(q_t),\\
[\gamma_t,\beta_t]&=h_s(s_t),\\
\widetilde{C}_t&=C_t'\odot(1+\gamma_t)+\beta_t.
\end{aligned}
\label{eq:state-conditioning}
\end{equation}
The 128-D scale and bias are broadcast spatially; the 17-D state
affects voxel features only through this modulation.

The position head, initialized from Module B's learned next-keypose head,
assigns a logit $p_{t,j}$ to every voxel. An offset head predicts a
three-dimensional within-voxel correction $\Delta_{t,j}$. With
$\widehat j_t=\arg\max_j p_{t,j}$, the continuous target position is
\begin{equation}
\widehat{x}_t=X_{\widehat j_t}
+s_{\mathrm{vox}}\odot\Delta_{t,\widehat j_t},
\label{eq:position-decode}
\end{equation}
where $s_{\mathrm{vox}}$ is the metric voxel size. For the ground-truth voxel
$j_t^\star$, the offset target is
$\Delta_t^\star=(x_t^\star-X_{j_t^\star})\oslash s_{\mathrm{vox}}
\in[-0.5,0.5]^3$. Global average pooling of $\widetilde C_t$, followed by
concatenation with $s_t$ and an MLP, produces a normalized quaternion
$\widehat r_t$ and gripper logit $\widehat g_t$. The policy loss is
\begin{equation}
\mathcal{L}_{\mathrm{policy}}
=\mathcal{L}_{\mathrm{heat}}
+\mathcal{L}_{\mathrm{offset}}
+0.5\mathcal{L}_{\mathrm{quat}}^{\mathrm{sign}}
+0.2\mathcal{L}_{\mathrm{gripper}}.
\label{eq:policy-loss}
\end{equation}
Here $\mathcal{L}_{\mathrm{heat}}$ is the next-keypose distribution loss,
$\mathcal{L}_{\mathrm{offset}}$ is smooth-L1 loss with $\beta=0.1$ at
$j_t^\star$, $\mathcal{L}_{\mathrm{quat}}^{\mathrm{sign}}
=1-|\langle\widehat r_t,r_t^\star\rangle|$, and
$\mathcal{L}_{\mathrm{gripper}}$ is binary cross-entropy.

\section{Experiments}
\label{sec:experiments}

\subsection{Dataset and Tasks}
\label{sec:exp-data-rewrite}

We build our camera-transfer benchmark on RLBench~1.2.0 \citep{james2020rlbench},
which drives the CoppeliaSim~4.1 physics engine \citep{rohmer2013vrep} through
PyRep \citep{james2019pyrep}, using a 7-DoF Franka Emika Panda arm with a
parallel-jaw gripper.  Demonstrations record synchronized $128\!\times\!128$ RGB, depth,
masks, intrinsics, extrinsics, and 17-D robot state.

\paragraph{Demonstrations and camera sampling}
An \emph{episode} is one expert demonstration of a sampled task instance;
a \emph{keypose} is a gripper open/close transition or the final expert frame.
For training and validation, we sample eight external cameras per episode
over the full azimuth, $20^\circ$--$70^\circ$ elevation, and 1.42--2.10~m
from the look-at point, rejecting views that do not keep the task target and robot base
visible. Each nonterminal frame pairs all eight external views with the
same-frame wrist image. Per task, 75 episodes are split 60/15 for
training/validation under seed 41, giving 480 distinct training viewpoints
and $2{,}830$--$8{,}559$ synchronized training frames.

\paragraph{Tasks}
We use PushButton (surface contact), ReachTarget (free-space reaching),
SlideBlockToTarget (planar pushing), OpenDrawer (multi-step articulated
manipulation), and PickAndLift (grasping and lifting). Before including a
task, we verified that its recorded expert keyposes replay to completion with
the motion planner used at evaluation.

\paragraph{Training and deployment inputs}
At deployment, Wand3D receives the external and wrist RGB images, both
intrinsics, the external pose estimated from the arm sweep, the wrist pose
from forward kinematics, and the robot state. Simulator depth and masks are
used only during training, as the optional occupancy target of Module B.
For every method, task frames and rewards from
test cameras are excluded from training and model selection.

\subsection{Training and Implementation}
\label{sec:exp-training-rewrite}

We train one policy per task in two stages and keep the DINOv2-S/14 encoder
frozen throughout. RGB images are resized from $128^2$ to $224^2$ for the
encoder, and projection uses the original intrinsics. Both stages use AdamW
for 40 epochs with weight decay $10^{-5}$. The representation (Module B)
trains first, with batch size 8 and learning rate $2\!\times\!10^{-4}$; its
checkpoint minimizes the next-keypose voxel error on the validation episodes
and is then frozen. The keypose head (Module C) trains with batch size 64 and
learning rate $5\!\times\!10^{-4}$, and its checkpoint is selected by a fixed
position--rotation criterion on the same validation episodes. We use no view
augmentation; viewpoint diversity comes only from resampling the eight
external cameras in every episode. The calibration detector is trained once
for all tasks (Section~\ref{sec:module-a}). Appendix~\ref{app:implementation}
lists the remaining settings and the software environment.

\subsection{Baselines}
\label{sec:exp-compared-rewrite}

We compare against two kinds of baselines: policy baselines, which replace
our representation and policy, and a calibration baseline, which replaces the
arm-as-wand calibration.

\paragraph{Policy baselines}
All policy baselines share our demonstrations and train/validation split;
Table~\ref{tab:compared-methods-rewrite} lists their deployment inputs.

\begin{table}[ht]
\centering
\caption{Deployment inputs of the compared methods.}
\label{tab:compared-methods-rewrite}
\small
\setlength{\tabcolsep}{3pt}
\renewcommand{\arraystretch}{1.15}
\newcommand{\tablehead}[1]{\begin{tabular}[c]{@{}c@{}}#1\end{tabular}}
\begin{tabular}{@{}lccccc@{}}
\toprule
\multicolumn{6}{@{}c@{}}{All methods use external-camera RGB and robot state.} \\
\midrule
\textbf{Method} &
\tablehead{\textbf{Wrist}\\\textbf{camera}\\\textbf{RGB}} &
\tablehead{\textbf{Known}\\\textbf{camera}\\\textbf{intrinsics}} &
\tablehead{\textbf{Arm-sweep}\\\textbf{camera}\\\textbf{pose}} &
\tablehead{\textbf{Depth}\\\textbf{predicted}\\\textbf{from RGB}} &
\tablehead{\textbf{Constant}\\\textbf{per-task}\\\textbf{language}\\\textbf{instruction}} \\
\midrule
\textbf{Wand3D (ours)} & $\checkmark$ & $\checkmark$ & $\checkmark$ & -- & -- \\
Pl\"ucker fusion & $\checkmark$ & $\checkmark$ & $\checkmark$ & -- & -- \\
RVT-2 & $\checkmark$ & $\checkmark$ & $\checkmark$ & $\checkmark$ & $\checkmark$ \\
RoboUniView & $\checkmark$ & $\checkmark$ & $\checkmark$ & -- & -- \\
PerAct & $\checkmark$ & $\checkmark$ & $\checkmark$ & $\checkmark$ & $\checkmark$ \\
DINO-BC & -- & -- & -- & -- & -- \\
\bottomrule
\end{tabular}
\end{table}

\emph{RGB policies.}
DINO-BC \citep{oquab2024dinov2,tsagkas2025temporal} attention-pools frozen
DINOv2-S/14 tokens from the external image, concatenates robot state, and
predicts a keypose through a 256-D MLP. Pl\"ucker fusion
\citep{plucker2025camera} attaches $[d,o\!\times\!d]$ to each external and
wrist visual token, using camera center $o$ and world-frame ray $d$ with the
reference fusion recipe and no depth supervision. Both minimize
$\lVert\widehat{x}-x^\star\rVert_2
+0.5\,\mathcal{L}_{\mathrm{quat}}^{\mathrm{sign}}
+0.2\,\mathcal{L}_{\mathrm{gripper}}$, where
$\mathcal{L}_{\mathrm{quat}}^{\mathrm{sign}}$ is a sign-invariant
quaternion loss, with AdamW for 40 epochs at batch size 64, learning rate
$5\!\times\!10^{-4}$, and weight decay $10^{-5}$.

\emph{RGB spatial representation.}
RoboUniView \citep{liu2024robouniview} is adapted to our
setting: its official view-transformer module (UVFormer) and occupancy--color pretraining are trained
on our data with the same DINOv2-S/14 features, and the frozen
representation feeds our keypose head. Its representation therefore receives
no keypose supervision. Appendix~\ref{app:robouniview} lists what is
kept from the official implementation and what is adapted.

\emph{RGB adaptations of 3-D policies.}
RVT-2 \citep{goyal2024rvt2} renders RGB-D point clouds from fixed virtual
views for Transformer keypose prediction, and PerAct
\citep{shridhar2022peract} voxelizes them into a $100^3$ grid processed by
Perceiver Q-attention. We keep both networks unchanged and replace their
sensed depth with depth predicted from RGB. The depth comes from Depth Anything V2
\citep{yang2024depthanythingv2} (metric ViT-S, pretrained on Hypersim),
fine-tuned on simulator RGB and depth from the training cameras and the wrist
camera. It replaces sensed depth both when the policies are trained and when
they are deployed; no depth from the test cameras is used
(Appendix~\ref{app:baselines}).
PerAct trains with the LAMB optimizer for at most 10,000 updates at effective batch
size eight, selecting checkpoints on validation episodes. A numerical-divergence
guard fixed before training stopped ReachTarget early, without using test outcomes.
RVT-2 and PerAct retain their training workspace bounds, which span a wider
$y$-range than our grid.

\paragraph{Calibration baseline}
DREAM \citep{lee2020dream} replaces our keypoint detector. We evaluate two
variants: zero-shot DREAM uses the released Panda weights (VGG-Q variant), and
fine-tuned DREAM further trains them on 400 self-labeled sweep frames from
eight training cameras, selecting the checkpoint on training-camera
validation only. Both variants pass their keypoints to the same buffered
multi-frame PnP as our solver. Detector training sets differ, so this
compares complete calibration pipelines.

\subsection{Evaluation Protocol and Metrics}
\label{sec:exp-evaluation-rewrite}

\paragraph{Test cameras}
All 40 test cameras are fixed in advance and unseen in training; both the
policies and the calibration are evaluated on them. Target-view
task data are never used for training or model selection, and a pre-task arm
sweep only estimates each camera's extrinsics. The training cameras cover all
azimuths, $20^\circ$--$70^\circ$ elevation, 1.42--2.10~m from the look-at
point, look-at offsets within 5~cm of the workspace center, zero roll, and a
$60^\circ$ field of view. We measure angular separation as the smallest angle
between a test camera's optical axis and those of the $480$ training cameras
for the same task.

\emph{Within training range.} Sixteen sampled and four standard RLBench
cameras lie on average $2.6^\circ$ (at most $6.7^\circ$) from the training
cameras across the five tasks; only the overhead camera lies slightly above
the elevation range ($72.2^\circ$).

\emph{Outside training range.} Twenty cameras leave the range in at least one
parameter. Four sit at $10^\circ$ and $0^\circ$ elevation, $12^\circ$--$26^\circ$
from the nearest training view. Sixteen are drawn at random, two for each of
eight shifts: higher elevation ($75^\circ$--$88^\circ$), shorter or longer
distance (1.05--1.30 or 2.35--2.80~m), a $40^\circ$ or $80^\circ$ field of
view, $15^\circ$--$45^\circ$ roll, a 0.15--0.30~m look-at offset (aim), and
combinations of two or three shifts. All cameras satisfy the training
visibility rule for the task target and robot base.
Appendix~\ref{app:per-camera} lists the position, angular separation, and
calibration error of every test camera.

\paragraph{Policy evaluation}
Policies are evaluated in closed loop by task success, and in open loop by
comparing their predictions at matched expert states.

\emph{Closed-loop execution.}
Each rollout uses one unseen external camera and the inputs in
Table~\ref{tab:compared-methods-rewrite}, predicting absolute keyposes
$[x,y,z,q_x,q_y,q_z,q_w,g]$. A motion planner executes each predicted pose with collision
checking disabled, and a discrete command opens or closes the gripper.
Success requires positive RLBench reward within eight actions; an invalid
action consumes the budget without ending the rollout. All methods share a
\emph{stuck-retry} wrapper that withdraws the arm and perturbs the next
prediction when consecutive predictions nearly coincide, at most twice.

Each camera is evaluated on 25 scene instances, with scenes, task variations,
camera poses, and episode seeds matched across methods; CoppeliaSim's motion
planning is not seeded, so repeated runs can differ. Every camera is
calibrated by its own arm sweep, and the five pose-using policies share these
estimates; DINO-BC uses none. Each camera set gives 500 trials per method and
task. For task $k$ with rollouts $i=1,\dots,N_k$, the success rate is
\begin{equation}
S_k=\frac{100}{N_k}\sum_{i=1}^{N_k}
\mathbf{1}\!\left[\text{RLBench reward}_{k,i}>0\right]\%,
\end{equation}
and the overall score is the mean of $S_k$ over the five tasks.
Appendix~\ref{app:evaluation} gives the remaining execution details: invalid
actions, the retry rule, and run-to-run variation.

\emph{Open-loop prediction analysis.}
Six trained policies are compared at matched expert states on
SlideBlockToTarget: 15 test episodes disjoint from training and validation,
the 20 test cameras within the training range, and every fourth frame give $8{,}140$ observations per model and condition.

Prediction accuracy is measured by position error
$\|\widehat{x}-x^\star\|_2$ relative to the expert target.
Cross-view disagreement is the median distance between predictions over
camera pairs at the same state. Trajectory curves interpolate
camera-mean error and pair-median disagreement to 11 normalized positions,
then take episode medians. Last-sampled-frame distributions pool 300
camera--episode pairs.

To assess visual dependence, we replace the external image with one from the
next episode at the same camera and frame index, cycling through episodes
and clipping the index to the replacement episode's length. Camera parameters,
robot state, and the wrist image remain fixed; for RVT-2 and PerAct, predicted depth
follows the replaced RGB. We measure prediction shift, averaged over
all sampled observations. Replacing the wrist image provides an additional
control.

\paragraph{Calibration evaluation}
The simulator's ground-truth camera poses are used only to score
calibration, never as an input to any policy. For each test camera, pose
error is the distance between the estimated and true camera centers and the
angle of the relative rotation. The comparison with DREAM uses the 20 test
cameras within the training range, and all three pipelines calibrate each
camera from the same 50-frame sweep. The reprojection residual is the mean image
distance between the 150 sweep detections and the projections of their
forward-kinematic points under the estimated pose, at $256\times256$
resolution. To measure how pose error moves the policy input, we project the
$16^3$ voxel centers with the estimated and with the true pose and take the
median image distance over the voxels visible in the true view, at the
$128\times128$ policy resolution, where one DINOv2 patch spans 8 pixels. As a
reference, we repeat this for 200 poses whose center and rotation errors have
the same sizes as the estimate's but random directions.

\section{Results and Analysis}
\label{sec:results-analysis}

\subsection{Closed-Loop Success on Unseen Cameras}
\label{sec:results-external}

Table~\ref{tab:external-main} reports closed-loop success on all 40 unseen
cameras. Wand3D achieves the highest average success overall and within each
camera set, and it is the only method that reaches $50\%$ on every task in both
sets. Over all 40 cameras, it also has the highest worst-camera success and is
the only method that succeeds at least once on every camera--task pair.

No baseline is strong on every task. RVT-2 and PerAct do well on ReachTarget
and PickAndLift but seldom complete SlideBlockToTarget and OpenDrawer, while
Pl\"ucker fusion and RoboUniView open the drawer nearly as often as Wand3D but
rarely lift the block. Wand3D's weakest task, PickAndLift, still succeeds in
about half of the rollouts. It is the only task on which Wand3D does not lead:
over all 40 cameras, RVT-2 is about six points higher, an advantage confined
to the cameras within the training range (Section~\ref{sec:results-viewpoint-robustness}).
Section~\ref{sec:results-failure} analyzes Wand3D's failures on this task.

DINO-BC, which receives neither the camera geometry nor the wrist image,
succeeds in about $6\%$ of the rollouts and never succeeds on 82 of the 200
camera--task pairs. A policy that maps the external image directly to actions
does not carry over to new camera placements, which sets the difficulty of the
benchmark.

\begin{table}[t]
\centering
\caption{Closed-loop success rate (\%) on 40 unseen cameras.}
\label{tab:external-main}
\footnotesize
\setlength{\tabcolsep}{1.5pt}
\sbox0{%
\begin{tabular}{l rrrrr r c rrrrr r c rrr}
\toprule
& \multicolumn{6}{c}{\textbf{Within training range (20 cameras)}}
& & \multicolumn{6}{c}{\textbf{Outside training range (20 cameras)}}
& & \multicolumn{3}{c}{\textbf{All 40 cameras}} \\
\cmidrule(lr){2-7}\cmidrule(lr){9-14}\cmidrule(l){16-18}
\textbf{Method} & Push & Reach & Slide & Drawer & Pick & \textbf{Avg.} & & Push & Reach & Slide & Drawer & Pick & \textbf{Avg.} & & \textbf{Avg.}$\uparrow$ & Worst$\uparrow$ & Zero$\downarrow$ \\
\midrule
\rowcolor{black!6}
\textbf{Wand3D (ours)} & \textbf{99.8} & \textbf{76.0} & \textbf{67.4} & \textbf{69.6} & 53.0 & \textbf{73.2} & & \textbf{100.0} & \textbf{76.2} & \textbf{64.2} & \textbf{71.4} & \textbf{50.6} & \textbf{72.5} & & \textbf{72.8} & \textbf{52.8} & \textbf{0} \\
Pl\"ucker fusion & 88.2 & 69.6 & 42.6 & 62.8 & 12.2 & 55.1 & & 87.6 & 71.0 & 45.6 & 62.4 & 10.6 & 55.4 & & 55.3 & 43.2 & 1 \\
\rowcolor{black!6}
RVT-2 & 78.0 & 74.6 & 10.8 & 25.0 & \textbf{71.6} & 52.0 & & 74.4 & 73.6 & 13.2 & 16.0 & 44.6 & 44.4 & & 48.2 & 21.6 & 24 \\
RoboUniView & 96.8 & 31.2 & 14.2 & 62.6 & 7.6 & 42.5 & & 97.6 & 30.4 & 12.8 & 62.0 & 6.8 & 41.9 & & 42.2 & 29.6 & 5 \\
\rowcolor{black!6}
PerAct & 58.4 & 69.0 & 12.4 & 1.2 & 54.0 & 39.0 & & 60.6 & 69.4 & 2.8 & 0.8 & 31.6 & 33.0 & & 36.0 & 19.2 & 54 \\
DINO-BC & 8.4 & 8.6 & 0.6 & 14.2 & 0.0 & 6.4 & & 8.8 & 5.2 & 1.2 & 11.0 & 0.8 & 5.4 & & 5.9 & 0.0 & 82 \\
\bottomrule
\end{tabular}}
\ifdim\wd0>\linewidth\sbox0{\resizebox{\linewidth}{!}{\usebox0}}\fi
\usebox0

\vspace{3pt}
\parbox{\wd0}{\footnotesize Entries are success rates over 25 rollouts per camera and task. \textbf{Avg.}: mean of the
five tasks. \textbf{Worst}: each task's lowest-scoring camera among the 40, averaged over tasks. \textbf{Zero}: number of
the 200 camera--task combinations with no success.}
\end{table}

\begin{figure}[t]
    \centering
    \includegraphics[width=\linewidth]{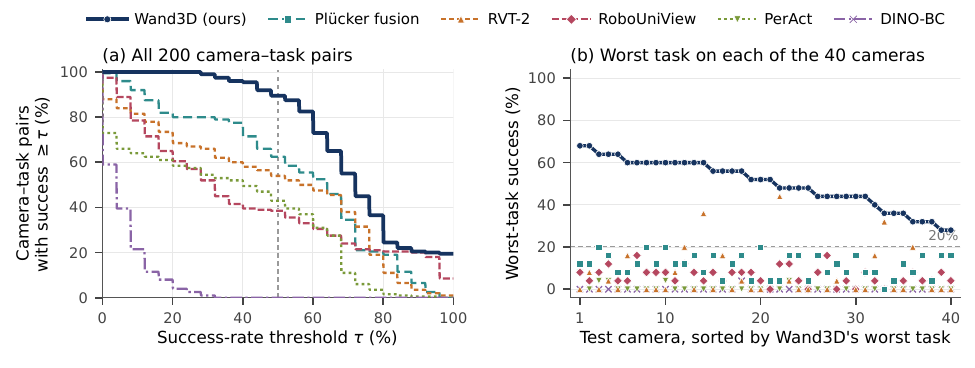}
    \caption{Success across all 40 cameras and five tasks. \textbf{(a)} Share
    of the 200 camera--task pairs whose success rate reaches the threshold
    $\tau$. \textbf{(b)} Lowest success over the five tasks on each camera.}
    \label{fig:main-comparison}
\end{figure}

Figure~\ref{fig:main-comparison} shows how this lead is distributed over
cameras and tasks. Wand3D reaches $50\%$ success on about nine in ten
camera--task pairs, while no baseline exceeds about six in ten
(Figure~\ref{fig:main-comparison}a). On every camera, Wand3D's weakest task
still succeeds in at least $28\%$ of the rollouts. Each baseline has a task
with at most $20\%$ success on at least 37 of the 40 cameras
(Figure~\ref{fig:main-comparison}b). The lead in Table~\ref{tab:external-main}
is therefore spread across cameras and tasks.

\subsection{Cameras Outside the Training Range}
\label{sec:results-viewpoint-robustness}

Section~\ref{sec:results-external} pooled all 40 test cameras. Here we look
separately at the 20 cameras outside the training range, which leave it in
elevation, distance, field of view, roll, or aim
(Section~\ref{sec:exp-evaluation-rewrite}), to see how each method changes as
the camera moves away from the training views.

\begin{figure}[!htb]
    \centering
    \includegraphics[width=\linewidth]{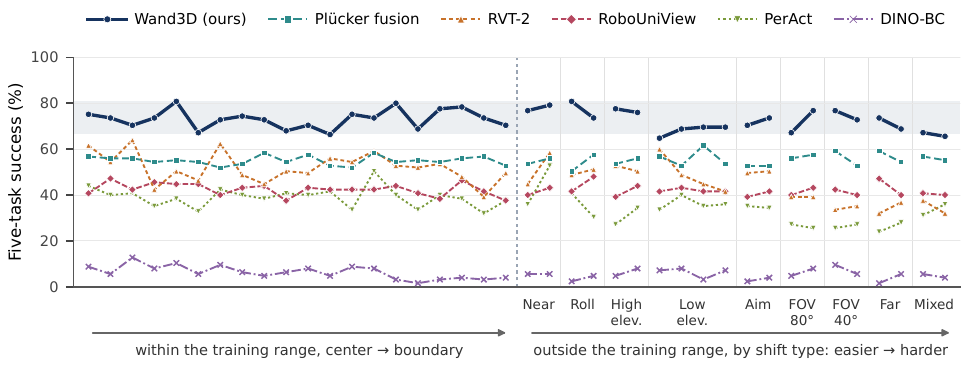}
    \caption{Five-task success on each of the 40 test cameras. Within the
    training range, cameras run from its center toward its boundary; outside
    it, they are grouped by shift type from easier to harder
    (Appendix~\ref{app:evaluation}). Shading: Wand3D's range within the
    training range. FOV: field of view.}
    \label{fig:ood-shift}
\end{figure}

Figure~\ref{fig:ood-shift} follows each method from the center of the training
range to its boundary and then through the cameras outside it, from easier to
harder shift types. Wand3D stays at the same level along this whole path.
Within the range, its success varies between $66\%$ and $81\%$ without
declining toward the boundary. Outside it, 18 of the 20 cameras fall in the
same interval and the other two lie less than two points below it. Its
average outside the range is less than one point below that within it, and it
is the best method on every one of the 40 cameras.

The baselines respond to the shifts in different ways. RVT-2 and PerAct lose
six to eight points on average, mostly on the distance and field-of-view
shifts and on PickAndLift, where RVT-2 falls from $71.6\%$ to $44.6\%$.
Pl\"ucker fusion and RoboUniView stay near their levels within the range, but
about 17 and 31 points below Wand3D. Wand3D therefore does not depend on the test
camera lying within the training range.

\subsection{Calibration Quality}
\label{sec:results-calibration}

We first check how well the pose solve fits the keypoints detected on the 40
test cameras. The mean reprojection residual
(Section~\ref{sec:exp-evaluation-rewrite}) is about 2 pixels on a typical
camera and at most 4.3 pixels, at $256\times256$ resolution.

\begin{figure}[!htb]
\centering
\begin{minipage}[c]{0.55\linewidth}
\centering
\captionof{table}{Camera pose error on the 20 test cameras within the
training range, each calibrated from the same 50 sweep frames.}
\label{tab:calibration}
\vspace{3pt}
\footnotesize
\setlength{\tabcolsep}{2.6pt}
\resizebox{\linewidth}{!}{%
\begin{tabular}{@{}lrrrrrrr@{}}
\toprule
& \multicolumn{3}{c}{\textbf{Center (cm)}}
& \multicolumn{3}{c}{\textbf{Rotation ($^\circ$)}}
& \textbf{Cams} \\
\cmidrule(lr){2-4}\cmidrule(lr){5-7}
\textbf{Estimator} & Mean & Med. & Max & Mean & Med. & Max & $>$10\,cm \\
\midrule
Arm-as-wand (ours) & 5.6 & 6.0 & \textbf{9.1} & 1.9 & 1.9 & \textbf{3.4} & \textbf{0} \\
DREAM, zero-shot & 61.8 & 19.1 & 708.6 & 8.2 & 6.4 & 23.7 & 16 \\
DREAM, fine-tuned & \textbf{4.5} & \textbf{3.1} & 12.7 & \textbf{1.6} & \textbf{1.2} & 3.8 & 3 \\
\bottomrule
\end{tabular}}
\end{minipage}\hfill
\begin{minipage}[c]{0.41\linewidth}
\centering
\includegraphics[width=\linewidth]{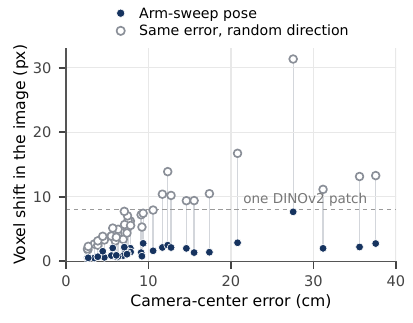}
\captionof{figure}{Image shift of the canonical grid against camera-center
error on the 40 test cameras.}
\label{fig:calibration-eval}
\end{minipage}
\end{figure}

Table~\ref{tab:calibration} compares the resulting poses with the two DREAM
variants on the 20 cameras within the training range. Applied zero-shot, DREAM
transfers poorly to the rendered images: most of its estimates are off by more
than 10~cm, and one is off by several meters. After fine-tuning on our
self-labeled sweep frames, DREAM is more accurate than our estimate on
average, so the self-labeled data also benefit another detector. Its errors,
however, are less uniform: three cameras exceed 10~cm, while ours stay below
10~cm on every camera.

The remaining pose errors barely move the canonical grid in the image
(Figure~\ref{fig:calibration-eval}). Relative to the ground-truth pose, the
projected voxels shift by a median of about 1 pixel within the training range
and 2 pixels outside it, well below the 8-pixel width of a DINOv2 patch, with
one camera approaching it. This holds even for the cameras whose centers are
off by 20 to 40~cm. Because the sweep minimizes reprojection error inside the
workspace that the grid covers, its translation and rotation errors largely
cancel; a pose error of the same size in a random direction would shift the
voxels about five times as far.

\subsection{Open-Loop Prediction Analysis}
\label{sec:results-canonical}

\begin{figure}[!htb]
    \centering
    \includegraphics[width=\linewidth,trim=0 0 0 7pt,clip]{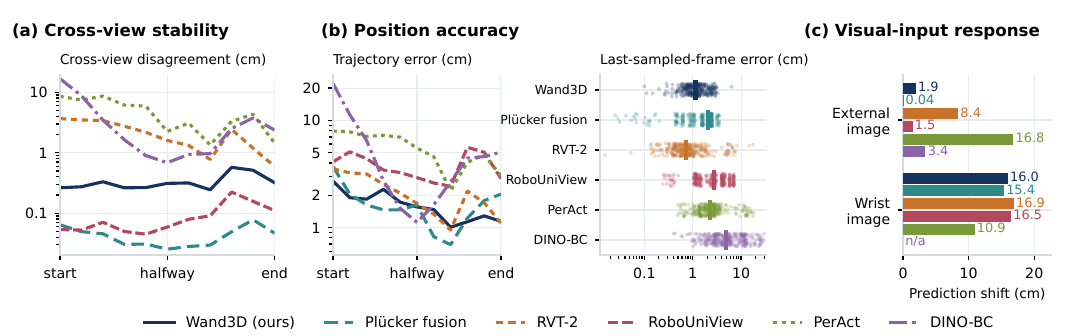}
    \caption{Open-loop predictions on SlideBlockToTarget. (a) Disagreement
    across cameras along the trajectory. (b) Position error along the trajectory
    and at the last sampled frame (points: camera--episode pairs; bars:
    medians). (c) Prediction shift when the external or wrist image is
    replaced.}
    \label{fig:canonical-field}
\end{figure}

Figure~\ref{fig:canonical-field} tests three properties at matched expert
states on SlideBlockToTarget (Section~\ref{sec:exp-evaluation-rewrite}): predictions should agree across cameras (a), be
accurate (b), and respond to the external image (c). Only Wand3D has all
three. RVT-2 and PerAct respond to the external image but disagree across
cameras, with a median disagreement of 2.2 and 4.3~cm against 0.3~cm for
Wand3D. Pl\"ucker fusion and RoboUniView agree across cameras even more
closely, but each lacks another property. Pl\"ucker fusion barely responds to
the external image: replacing it moves the prediction by only $0.04$~cm,
against $1.9$~cm for Wand3D. RoboUniView responds to the image but is less
accurate, with a mean error of 4.7~cm against 2.8~cm for Wand3D. Replacing the
wrist image moves every method that uses it substantially (DINO-BC has no
wrist input), so the test is sensitive to image content.

Accuracy at expert states alone does not explain the closed-loop results.
Wand3D, Pl\"ucker fusion, and RVT-2 have nearly the same mean error on this
task (2.4 to 2.8~cm), yet on the same 20 cameras they complete it in $67\%$,
$43\%$, and $11\%$ of the closed-loop rollouts (Table~\ref{tab:external-main}).
The two baselines differ from Wand3D in the other two properties: RVT-2's
predictions change with the viewpoint, and Pl\"ucker fusion predicts mainly
from the wrist image and the robot state. In closed loop, the policy's own
actions take it away from the expert states, which suggests that predictions
must also be consistent across cameras and grounded in the external view to
remain reliable there.

\subsection{Failure Analysis}
\label{sec:results-failure}

PickAndLift is Wand3D's weakest task, with about half of its rollouts
succeeding. We examine whether these failures are tied to particular cameras
or to particular scenes. Each of the 25 test scenes is run from all 20
cameras within the training range. One scene fails from all 20 cameras, while
other scenes succeed in up to $95\%$ of their runs. No camera fails on every
scene: the weakest camera still succeeds in $28\%$ of them. The failures are
thus tied mainly to the scene.

We also re-ran the same evaluation with the object states logged after every
executed keypose, and sorted its 236 failed rollouts out of 500 by what
happened to the block. In $58.1\%$ of them, the block is dropped after being
grasped. In $22.5\%$, it is never grasped. In the remaining $19.5\%$, the
gripper holds the block to the end but does not lift it to the target. In
$77.5\%$ of the failures, the policy has therefore already reached and
grasped the block, so most failures occur after it has located the block in
the scene.

\subsection{Ablation Study}
\label{sec:results-ablation}

Table~\ref{tab:formal-ablation} removes or replaces one component at a time.
Rows~2 and~12 keep the trained policy and only replace the estimated camera
poses with ground truth; every other variant is retrained. Rows~1--10 use the
20 test cameras within the training range, and rows~11--13 the 20 outside it.

\begin{table}[ht]
\centering
\caption{Ablations of Wand3D within (rows 1--10) and outside (rows 11--13) the training range.}
\label{tab:formal-ablation}
\small
\setlength{\tabcolsep}{6pt}
\sbox0{%
\begin{tabular}{clrrrrrrr}
\toprule
\textbf{Row} & \textbf{Variant} & \textbf{Push} & \textbf{Reach} &
\textbf{Slide} & \textbf{Drawer} & \textbf{Pick} &
\textbf{Avg.} & \textbf{$\Delta$} \\
\midrule
1 & Full Wand3D & 99.8 & 76.0 & 67.4 & 69.6 & 53.0 & 73.2 & --- \\
\midrule
\multicolumn{9}{@{}l}{\emph{External-camera pose (policy fixed)}} \\
\rowcolor{black!6}
2 & Ground-truth camera pose & 100.0 & 75.6 & 66.6 & 71.6 & 56.0 & 74.0 & +0.8 \\
\midrule
\multicolumn{9}{@{}l}{\emph{Canonical 3-D representation (retrain representation and policy)}} \\
3 & w/o geometric projection & 86.0 & 64.2 & 6.0 & 48.0 & 1.4 & 41.1 & $-$32.0 \\
\rowcolor{black!6}
4 & Learned deformable sampling & 99.6 & 77.2 & 66.4 & 67.4 & 50.8 & 72.3 & $-$0.9 \\
5 & External only (w/o wrist) & 86.2 & 41.4 & 35.4 & 36.2 & 17.4 & 43.3 & $-$29.8 \\
\rowcolor{black!6}
6 & Wrist only (w/o external) & 96.6 & 60.2 & 24.4 & 67.6 & 17.0 & 53.2 & $-$20.0 \\
7 & w/o 3-D refinement & 97.0 & 69.6 & 14.8 & 61.0 & 26.2 & 53.7 & $-$19.4 \\
\rowcolor{black!6}
8 & w/o occupancy supervision & 96.6 & 82.2 & 68.2 & 70.4 & 57.6 & 75.0 & +1.8 \\
\midrule
\multicolumn{9}{@{}l}{\emph{Keypose head (retrain policy)}} \\
9 & w/o explicit 17-D state & 91.4 & 76.2 & 58.0 & 71.6 & 49.6 & 69.4 & $-$3.8 \\
\rowcolor{black!6}
10 & w/o continuous offset & 97.0 & 75.2 & 65.8 & 25.0 & 42.2 & 61.0 & $-$12.1 \\
\midrule
\multicolumn{9}{@{}l}{\emph{Outside the training range (20 cameras)}} \\
11 & Full Wand3D & 100.0 & 76.2 & 64.2 & 71.4 & 50.6 & 72.5 & --- \\
\rowcolor{black!6}
12 & Ground-truth camera pose & 100.0 & 74.0 & 62.0 & 67.8 & 51.6 & 71.1 & $-$1.4 \\
13 & External only (w/o wrist) & 52.2 & 32.4 & 18.2 & 17.6 & 11.4 & 26.4 & $-$46.1 \\
\bottomrule
\end{tabular}}
\ifdim\wd0>\linewidth\sbox0{\resizebox{\linewidth}{!}{\usebox0}}\fi
\usebox0

\vspace{3pt}
\parbox{\wd0}{\footnotesize
$\Delta$: change in average success (points) from row~1, or from row~11 for rows~12--13.}
\end{table}

\paragraph{Camera pose}
Giving the same policy ground-truth poses changes average success by only
$+0.8$ points within the training range (row~2) and $-1.4$ points outside it
(row~12), where calibration errors reach 37.5~cm. This agrees with the small
voxel shifts in Section~\ref{sec:results-calibration}: the pose that the robot
recovers is sufficient for reusing the policy.

\paragraph{Feature projection}
Geometric projection is the component that matters most. In row~3, each voxel
attends to all image tokens through learned attention, and the camera
intrinsics and extrinsics are encoded into the attention queries and keys
instead of being used for projection. Success drops by 32.0 points, the
largest drop within the training range, although this variant has more parameters.
Replacing bilinear sampling at the projected point with deformable attention
around it, which learns sampling offsets and weights, gives $72.3\%$ (row~4),
close to the full model, at 2.6 times the training time per step. Once
features are read at the projected locations, the sampling scheme matters
little. Row~4 uses the same kind of operator as RoboUniView, so RoboUniView's
lower success in Table~\ref{tab:external-main} cannot be attributed to its
operator.

\paragraph{Wrist and external cameras}
The two cameras complement each other. Removing the wrist camera lowers
success by 29.8 points (row~5), and removing the external camera lowers it by
20.0 points (row~6), mostly on SlideBlockToTarget and PickAndLift. The
wrist-only variant does not use the external camera, so its success does not
depend on where that camera is placed. Outside the training range, the
external-only variant falls to $26.4\%$ (row~13), while the full model stays
19.3 points above the wrist-only variant, about the same margin as within the
range, and above it on every one of the 20 outside cameras. The external
camera thus contributes as much outside the training range as within it.

\paragraph{3-D refinement}
The refinement exchanges information between neighboring voxels after the
per-voxel fusion. Without it, success drops by 19.4 points (row~7), mostly on
SlideBlockToTarget and PickAndLift.

\paragraph{Occupancy supervision}
Training uses depth in two places: as the occupancy target, and to select the
occupied voxels on which the gripper term is evaluated
(Section~\ref{sec:module-b}). Removing the occupancy objective gives similar
success (row~8), and so does removing both uses of depth. Depth supervision is therefore optional, and Wand3D can be trained from RGB
images and robot kinematics alone.

\paragraph{Robot state}
Removing the robot state from the keypose head costs 3.8 points (row~9),
mainly on SlideBlockToTarget and PushButton. The robot's kinematics still
enter the model through the wrist-camera pose used for projection.

\paragraph{Within-voxel offset}
Without the offset, predicted positions are limited to voxel centers. Success
falls by 12.1 points (row~10), most on OpenDrawer, from $69.6\%$ to
$25.0\%$, where the gripper has to reach the handle precisely.

\section{Limitations and Future Work}
\label{sec:limitations}

\paragraph{Simulation}
All results come from RLBench and CoppeliaSim. The projective lifting makes no
simulator-specific assumption, and the wrist-camera pose it uses comes from
forward kinematics, which is equally available on a physical robot. The
keypoint detector, however, is trained on rendered images. Evaluation on a
physical robot is the most direct next step. Because the sweep labels come
from forward kinematics, the detector could be adapted to real images using
sweeps recorded by a few calibrated cameras, without manual annotation.

\paragraph{Camera assumptions}
Wand3D assumes known intrinsics for both cameras and an external camera that
stays fixed during a task, sees the arm during the sweep, and sees the task
region during execution. Recalibrating online when the camera moves, and
estimating the intrinsics from the same sweep, would relax the first two
assumptions. The 20 cameras outside the training range cover nine kinds of
shift; mapping how far each kind can extend is a natural follow-up.

\paragraph{Policy scope}
Each task has its own policy, which predicts one keypose at a time on a
$16^3$ grid over a workspace box fixed before training, and relies on a motion
planner to reach it. Shared task-conditioned policies, grids that adapt to the
workspace, and feedback during execution could extend the approach to
multi-task settings, new workspaces, and tasks that require continuous
control.

\section{Conclusion}
\label{sec:conclusion}

We presented Wand3D, which enables policy reuse after external-camera
relocation without new demonstrations or fine-tuning. Wand3D uses the robot
as the reference for both calibration and representation: an arm sweep
locates the moved camera, and observations are organized in the robot's
workspace, so each voxel keeps the same physical meaning after the camera
moves. Across five tasks and
40 unseen cameras, it achieves the highest average success both within and
outside the training range and is the only method that reaches $50\%$ on
every task in both camera sets, with almost no degradation outside the range.
The recovered poses are sufficient for control, as their translation and
rotation errors largely cancel in the projected grid. Wand3D remains
consistent across cameras while using both the external and the wrist view.
Geometric projection, the combination of the two views, and 3-D refinement are
its most important components, and it can be trained as well as deployed
without depth.

\appendix
\section{Implementation Details}
\label{app:implementation}

Table~\ref{tab:hyperparameters} collects the settings of Wand3D. One policy is
trained per task with training seed 41, which also fixes the train/validation
split of the demonstrations.

\begin{table}[H]
\centering
\caption{Settings of Wand3D. Module B is trained first and frozen before
Module C is trained.}
\label{tab:hyperparameters}
\small
\begin{tabular}{@{}lp{0.68\linewidth}@{}}
\toprule
\textbf{Setting} & \textbf{Value} \\
\midrule
Image encoder & DINOv2-S/14, frozen; $128^2$ RGB resized to $224^2$; $384\times16\times16$ features \\
Canonical grid & $16^3$ voxels over $x\in[-0.2,0.8]$, $y\in[-0.45,0.45]$, $z\in[0.6,1.65]$~m \\
& ($y\in[-0.525,0.525]$~m for PickAndLift) \\
Per-view volume & 389 channels: 384 sampled features, depth, ray direction (3), visibility \\
Fusion & two $1\times1\times1$ convolutions ($778\to128$), two 3-D residual blocks \\
Representation loss & Eq.~\eqref{eq:representation-loss}; occupancy positive weight $\min(N_-/\max(N_+,1),50)$ \\
Representation training & AdamW, 40 epochs, batch 8, learning rate $2\times10^{-4}$, weight decay $10^{-5}$ \\
Representation selection & lowest validation next-keypose voxel error \\
Keypose head & 3-D residual block, FiLM from the 17-D state, voxel logits, offset, rotation, gripper \\
Policy loss & Eq.~\eqref{eq:policy-loss}; smooth-L1 offset with $\beta=0.1$ \\
Policy training & AdamW, 40 epochs, batch 64, learning rate $5\times10^{-4}$, weight decay $10^{-5}$ \\
Policy selection & fixed position--rotation criterion on validation episodes \\
Augmentation & none; eight external cameras resampled per episode \\
\bottomrule
\end{tabular}
\end{table}

\paragraph{Compute and software}
Wand3D, its ablations, and all closed-loop evaluations run on a single
consumer GPU (NVIDIA RTX 4090). RoboUniView's pretraining runs on an NVIDIA
A100 with the same code, data, and PyTorch and CUDA versions
(Appendix~\ref{app:robouniview}). The software stack is CoppeliaSim~4.1,
RLBench~1.2.0, PyRep, Python~3.8, PyTorch~2.4.1, and CUDA~12.1.

\section{Calibration Details}
\label{app:calibration}

\paragraph{Keypoint detector}
The detector is a heatmap head on frozen DINOv2 features that outputs one
heatmap per keypoint (gripper tip, wrist-camera mount, elbow). Its training
set contains $16{,}384$ sweep frames at $256\times256$ resolution from 256
cameras sampled at $20^\circ$--$70^\circ$ elevation, split 224/32 by camera so
that no validation camera appears in training. None of these cameras is a test
camera. Labels are the projections of the forward-kinematic keypoint positions
under the known poses of these cameras. On the validation cameras, the
detected keypoints lie on average 1.98 pixels from their labels. The detector
is trained once and used for every task and test camera.

\paragraph{Pose solve}
Each test camera is calibrated from the first $N=50$ frames of the sweep, with
solver seed 101. The DLT initialization uses a confidence-weighted random
subset of 75\% of the correspondences and falls back to all of them if that
subset is degenerate. The robust refinement of Eq.~\eqref{eq:wand-pnp} then
uses all 150 correspondences. The resulting pose is computed once per camera
and shared by every pose-using method. Table~\ref{tab:cameras} lists the
errors of all 40 estimates.

\section{Baseline Details}
\label{app:baselines}

\paragraph{Depth estimator for RVT-2 and PerAct}
The depth estimator is fine-tuned on training-split episodes, and the
checkpoint with the lowest mean per-image AbsRel on validation-split episodes
is frozen and shared by all five tasks.

\paragraph{RoboUniView}
\label{app:robouniview}
We port the official implementation and keep its representation and
pretraining recipe where our setting allows. Table~\ref{tab:robouniview}
lists what is kept and what is adapted. The adaptations align RoboUniView
with the inputs, grid, and keypose interface shared by all methods in our
comparison. Two choices deviate from the official recipe because the
official setting failed in our data. First, the official learning rate of
$10^{-3}$ diverged after warm-up, so we use $3\times10^{-4}$, the best of
$\{10^{-3},3\times10^{-4},10^{-4}\}$ that remained stable. Second, the
policy reads the representation checkpoint with the lowest validation
pretraining loss. We also trained policies on the final-epoch representation;
they were worse on the validation episodes of all five tasks, so the reported
baseline uses the stronger checkpoint.

\begin{table}[!htbp]
\centering
\caption{RoboUniView in our comparison: components kept from the official
implementation and components adapted to our setting.}
\label{tab:robouniview}
\small
\begin{tabular}{@{}p{0.27\linewidth}p{0.33\linewidth}p{0.33\linewidth}@{}}
\toprule
\textbf{Component} & \textbf{Official} & \textbf{In our comparison} \\
\midrule
View transformer (UVFormer) & 2 decoder layers, hidden size 1024, 8 heads, 4 sampling points & kept \\
Projection of reference points & official rule, including integer truncation & kept \\
3-D decoder and pretraining loss & occupancy (balanced BCE) and color (masked L1) & kept; representation frozen after pretraining \\
Optimizer & AdamW, weight decay 0.1, 5000 warm-up steps, gradient clip 1.0, batch 60 & kept; batch of 60 accumulated over four micro-batches \\
Learning rate & $10^{-3}$ & $3\times10^{-4}$ (official value diverged) \\
Image features & CLIP ViT-L/14 & frozen DINOv2-S/14 with a learned per-camera projection to 1024 channels \\
Grid & $20\times20$ BEV cells, 5 heights & $16\times16$ cells aligned with our voxel centers, 10 heights over 0.6--1.65~m, 16 output levels \\
Pretraining data & CALVIN & our training split, cameras, and frames; occupancy and color targets from the training cameras \\
Epochs & 60 & 40, as for Wand3D (60 for PushButton under a continuation rule fixed in advance) \\
Action head & OpenFlamingo with LSTM & our keypose head (Section~\ref{sec:module-c}), trained on the frozen representation \\
\bottomrule
\end{tabular}
\end{table}

\section{Evaluation Details}
\label{app:evaluation}

\paragraph{Execution}
An \texttt{EndEffectorPoseViaPlanning} controller executes each predicted
pose with collision checking disabled, and a \texttt{Discrete} controller
applies the gripper command. Predicted targets are executed as emitted. When
the simulator rejects a target with an \texttt{InvalidActionError}, the
rejected action consumes one of the eight actions and the rollout continues;
other exceptions end the rollout as a failure.

\paragraph{Stuck retry}
When two consecutive predictions differ by less than 2~cm and $5^\circ$, the
arm withdraws to its initial pose and the next prediction receives a seeded
uniform perturbation in $[-2,2]$~cm. At most two such recoveries occur per
rollout, and both the withdrawal and the perturbed action count toward the
eight-action budget. The same wrapper is applied to every method, ablation,
and camera.

\paragraph{Camera order in Figure~\ref{fig:ood-shift}}
Within the training range, each camera is placed by the larger of its
elevation and distance offsets from the center of the range, each normalized so
that the boundary lies at 1; azimuth is unrestricted in training. Outside the
range, shift types are ordered by the mean five-task success of the five
pose-using methods, from highest to lowest, and the cameras of each type by
the size of their shift.

\paragraph{Run-to-run variation}
Scenes, task variations, camera poses, and episode seeds are matched across
methods, but CoppeliaSim's motion planner draws from a random number
generator that our seed does not control. Rerunning one configuration
unchanged moved its average success by about four percentage points, so we do
not interpret differences of that size.

\section{Test Cameras}
\label{app:per-camera}

Table~\ref{tab:cameras} describes the 40 test cameras and the calibration
error of each.

\begin{table}[H]
\centering
\caption{The 40 test cameras. Azimuth, elevation, and distance are measured from the workspace center $(0.3, 0, 0.95)$~m in the robot frame. Separation is the smallest angle between the camera\textquotesingle s optical axis and those of the 480 training cameras, averaged over the five tasks. Calibration errors are those of the arm-sweep estimate used in every experiment; voxel shift is the median image displacement of the projected grid relative to the ground-truth pose.}
\label{tab:cameras}
\scriptsize
\setlength{\tabcolsep}{3.2pt}
\resizebox{\linewidth}{!}{%
\begin{tabular}{@{}llrrrrrrrrr@{}}
\toprule
\textbf{Camera} & \textbf{Shift} & \textbf{Az.\,($^\circ$)} & \textbf{El.\,($^\circ$)} & \textbf{Dist.\,(m)} & \textbf{FOV\,($^\circ$)} & \textbf{Roll\,($^\circ$)} & \textbf{Sep.\,($^\circ$)} & \textbf{Center\,(cm)} & \textbf{Rot.\,($^\circ$)} & \textbf{Voxel\,(px)} \\
\midrule
\multicolumn{11}{@{}l}{\emph{Within training range}} \\
S01 & -- & 183 & 68 & 1.92 & 60 & 0 & 1.6 & 6.3 & 1.9 & 0.7 \\
S02 & -- & 235 & 43 & 1.95 & 60 & 0 & 2.5 & 2.7 & 0.9 & 0.3 \\
S03 & -- & 201 & 55 & 1.65 & 60 & 0 & 2.2 & 6.0 & 2.1 & 0.8 \\
S04 & -- & 124 & 26 & 2.02 & 60 & 0 & 4.6 & 6.9 & 1.3 & 0.9 \\
S05 & -- & 193 & 25 & 1.46 & 60 & 0 & 3.1 & 7.8 & 2.8 & 2.0 \\
S06 & -- & 137 & 45 & 1.75 & 60 & 0 & 2.2 & 3.4 & 1.3 & 0.5 \\
S07 & -- & 337 & 20 & 1.50 & 60 & 0 & 1.1 & 6.3 & 2.2 & 0.7 \\
S08 & -- & 21 & 66 & 1.66 & 60 & 0 & 3.1 & 7.5 & 2.9 & 1.3 \\
S09 & -- & 221 & 37 & 1.83 & 60 & 0 & 2.5 & 5.5 & 2.0 & 0.8 \\
S10 & -- & 202 & 32 & 1.90 & 60 & 0 & 4.1 & 9.1 & 3.4 & 1.3 \\
S11 & -- & 58 & 25 & 1.59 & 60 & 0 & 3.3 & 4.7 & 1.4 & 0.6 \\
S12 & -- & 78 & 42 & 1.62 & 60 & 0 & 2.3 & 2.6 & 0.8 & 0.6 \\
S13 & -- & 171 & 31 & 1.87 & 60 & 0 & 2.4 & 3.8 & 1.1 & 0.7 \\
S14 & -- & 38 & 70 & 2.06 & 60 & 0 & 1.8 & 7.4 & 2.4 & 1.6 \\
S15 & -- & 257 & 43 & 1.80 & 60 & 0 & 3.4 & 3.9 & 1.6 & 0.7 \\
S16 & -- & 234 & 32 & 1.74 & 60 & 0 & 3.2 & 2.7 & 1.2 & 0.5 \\
Front & -- & 0 & 31 & 1.57 & 60 & 0 & 2.7 & 7.1 & 2.7 & 1.9 \\
L.\ shoulder & -- & 157 & 63 & 1.65 & 60 & 0 & 1.5 & 4.5 & 2.1 & 1.5 \\
R.\ shoulder & -- & 203 & 63 & 1.65 & 60 & 0 & 1.1 & 7.8 & 2.3 & 1.4 \\
Overhead & -- & 180 & 72 & 1.90 & 60 & 0 & 4.3 & 6.0 & 0.7 & 0.8 \\
\midrule
\multicolumn{11}{@{}l}{\emph{Outside training range}} \\
Low-1 & low elevation & 45 & 10 & 1.75 & 60 & 0 & 15.0 & 17.4 & 4.9 & 1.4 \\
Low-2 & low elevation & 45 & 0 & 1.75 & 60 & 0 & 24.3 & 15.5 & 4.5 & 1.3 \\
Low-3 & low elevation & 225 & 10 & 1.75 & 60 & 0 & 13.6 & 5.5 & 2.1 & 0.9 \\
Low-4 & low elevation & 225 & 0 & 1.75 & 60 & 0 & 23.1 & 9.4 & 4.1 & 2.8 \\
High-1 & high elevation & 89 & 82 & 1.57 & 60 & 0 & 15.5 & 11.7 & 4.7 & 2.1 \\
High-2 & high elevation & 292 & 74 & 1.63 & 60 & 0 & 7.7 & 10.6 & 3.4 & 1.6 \\
Near-1 & near & 11 & 34 & 1.26 & 60 & 0 & 3.5 & 7.5 & 3.1 & 1.2 \\
Near-2 & near & 274 & 22 & 1.27 & 60 & 0 & 2.9 & 5.7 & 1.9 & 2.1 \\
Far-1 & far & 119 & 30 & 2.78 & 60 & 0 & 2.9 & 31.2 & 3.1 & 2.0 \\
Far-2 & far & 326 & 26 & 2.73 & 60 & 0 & 2.8 & 35.6 & 3.7 & 2.2 \\
Tele-1 & FOV $40^\circ$ & 143 & 37 & 1.72 & 40 & 0 & 3.4 & 12.3 & 4.2 & 2.5 \\
Tele-2 & FOV $40^\circ$ & 318 & 22 & 1.97 & 40 & 0 & 4.7 & 12.7 & 1.8 & 2.1 \\
Wide-1 & FOV $80^\circ$ & 10 & 47 & 2.07 & 80 & 0 & 2.4 & 37.5 & 6.1 & 2.7 \\
Wide-2 & FOV $80^\circ$ & 352 & 30 & 1.43 & 80 & 0 & 5.0 & 6.1 & 2.5 & 0.9 \\
Roll-1 & roll & 159 & 66 & 1.78 & 60 & 19 & 2.1 & 7.4 & 1.6 & 1.1 \\
Roll-2 & roll & 335 & 57 & 1.65 & 60 & 38 & 2.2 & 20.8 & 7.6 & 2.9 \\
Aim-1 & aim & 175 & 33 & 1.74 & 60 & 0 & 2.5 & 7.1 & 4.4 & 2.2 \\
Aim-2 & aim & 193 & 66 & 2.05 & 60 & 0 & 2.2 & 9.2 & 2.7 & 0.8 \\
Comb-1 & low el.\,+\,far\,+\,aim & 6 & 12 & 2.11 & 60 & 0 & 10.8 & 14.6 & 5.0 & 2.0 \\
Comb-2 & near\,+\,roll & 190 & 54 & 1.16 & 60 & 34 & 1.5 & 27.5 & 13.0 & 7.7 \\
\bottomrule
\end{tabular}}
\end{table}


\begin{thebibliography}{35}
\providecommand{\natexlab}[1]{#1}
\providecommand{\url}[1]{\texttt{#1}}
\expandafter\ifx\csname urlstyle\endcsname\relax
  \providecommand{\doi}[1]{doi: #1}\else
  \providecommand{\doi}{doi: \begingroup \urlstyle{rm}\Url}\fi

\bibitem[Acar et~al.(2024)Acar, Binici, Tekirdag, and Wu]{acar2024distillation}
Cihan Acar, Kuluhan Binici, Alp Tekirdag, and Yan Wu.
\newblock Visual-policy learning through multi-camera view to single-camera
  view knowledge distillation for robot manipulation tasks.
\newblock \emph{IEEE Robot. Autom. Lett.}, 9\penalty0 (1):\penalty0 691--698,
  2024.
\newblock \doi{10.1109/LRA.2023.3336245}.

\bibitem[Chen et~al.(2024)Chen, Xu, Dharmarajan, Irshad, Cheng, Keutzer,
  Tomizuka, Vuong, and Goldberg]{chen2024roviaug}
Lawrence~Yunliang Chen, Chenfeng Xu, Karthik Dharmarajan, Muhammad~Zubair
  Irshad, Richard Cheng, Kurt Keutzer, Masayoshi Tomizuka, Quan Vuong, and Ken
  Goldberg.
\newblock {RoVi-Aug}: Robot and viewpoint augmentation for cross-embodiment
  robot learning.
\newblock In \emph{Proc. Conf. Robot Learn. (CoRL)}, 2024.

\bibitem[Fei et~al.(2026)Fei, Wang, Shi, et~al.]{fei2026liberoplus}
Senyu Fei, Siyin Wang, Junhao Shi, et~al.
\newblock {LIBERO-Plus}: A progressive robustness benchmark for
  visual-language-action models.
\newblock In \emph{Proc. IEEE/CVF Conf. Comput. Vis. Pattern Recognit. (CVPR)},
  2026.

\bibitem[Gervet et~al.(2023)Gervet, Xian, Gkanatsios, and
  Fragkiadaki]{gervet2023act3d}
Theophile Gervet, Zhou Xian, Nikolaos Gkanatsios, and Katerina Fragkiadaki.
\newblock {Act3D}: {3D} feature field transformers for multi-task robotic
  manipulation.
\newblock In \emph{Proc. Conf. Robot Learn. (CoRL)}, 2023.

\bibitem[Goyal et~al.(2023)Goyal, Xu, Guo, Blukis, Chao, and Fox]{goyal2023rvt}
Ankit Goyal, Jie Xu, Yijie Guo, Valts Blukis, Yu-Wei Chao, and Dieter Fox.
\newblock {RVT}: Robotic view transformer for {3D} object manipulation.
\newblock In \emph{Proc. Conf. Robot Learn. (CoRL)}, 2023.

\bibitem[Goyal et~al.(2024)Goyal, Blukis, Xu, Guo, Chao, and
  Fox]{goyal2024rvt2}
Ankit Goyal, Valts Blukis, Jie Xu, Yijie Guo, Yu-Wei Chao, and Dieter Fox.
\newblock {RVT-2}: Learning precise manipulation from few demonstrations.
\newblock In \emph{Proc. Robot.: Sci. Syst. (RSS)}, 2024.

\bibitem[Harley et~al.(2023)Harley, Fang, Li, Ambrus, and
  Fragkiadaki]{harley2023simplebev}
Adam~W. Harley, Zhaoyuan Fang, Jie Li, Rares Ambrus, and Katerina Fragkiadaki.
\newblock {Simple-BEV}: What really matters for multi-sensor {BEV} perception?
\newblock In \emph{Proc. IEEE Int. Conf. Robot. Autom. (ICRA)}, 2023.

\bibitem[Heo et~al.(2026)Heo, Woo, Kim, Kim, Lee, Lee, and Kim]{anycamvla2026}
Hyeongjun Heo, Seungyeon Woo, Sang~Min Kim, Junho Kim, Junho Lee, Yonghyeon
  Lee, and Young~Min Kim.
\newblock {AnyCamVLA}: Zero-shot camera adaptation for viewpoint robust
  vision-language-action models.
\newblock In \emph{Proc. IEEE/RSJ Int. Conf. Intell. Robots Syst. (IROS)},
  2026.

\bibitem[James et~al.(2019)James, Freese, and Davison]{james2019pyrep}
Stephen James, Marc Freese, and Andrew~J. Davison.
\newblock {PyRep}: Bringing {V-REP} to deep robot learning.
\newblock arXiv:1906.11176, 2019.

\bibitem[James et~al.(2020)James, Ma, Arrojo, and Davison]{james2020rlbench}
Stephen James, Zicong Ma, David~Rovick Arrojo, and Andrew~J. Davison.
\newblock {RLBench}: The robot learning benchmark \& learning environment.
\newblock \emph{IEEE Robot. Autom. Lett.}, 5\penalty0 (2):\penalty0 3019--3026,
  2020.
\newblock \doi{10.1109/LRA.2020.2974707}.

\bibitem[Jangir et~al.(2022)Jangir, Hansen, Ghosal, Jain, and
  Wang]{jangir2022lookcloser}
Rishabh Jangir, Nicklas Hansen, Sambaran Ghosal, Mohit Jain, and Xiaolong Wang.
\newblock Look closer: Bridging egocentric and third-person views with
  transformers for robotic manipulation.
\newblock \emph{IEEE Robot. Autom. Lett.}, 7\penalty0 (2):\penalty0 3046--3053,
  2022.
\newblock \doi{10.1109/LRA.2022.3144512}.

\bibitem[Jeong et~al.(2026)Jeong, Chun, and Kim]{jeong2026vila}
Youngjoon Jeong, Junha Chun, and Taesup Kim.
\newblock Learning to act robustly with view-invariant latent actions.
\newblock arXiv:2601.02994, 2026.

\bibitem[Ji et~al.(2024)Ji, Qiu, Zou, and Wang]{ji2024graspsplats}
Mazeyu Ji, Ri-Zhao Qiu, Xueyan Zou, and Xiaolong Wang.
\newblock {GraspSplats}: Efficient manipulation with {3D} feature splatting.
\newblock In \emph{Proc. Conf. Robot Learn. (CoRL)}, 2024.

\bibitem[Jiang et~al.(2026)Jiang, Ji, Tan, Fang, Bhattad, Guizilini, and
  Walter]{plucker2025camera}
Tianchong Jiang, Jingtian Ji, Xiangshan Tan, Jiading Fang, Anand Bhattad, Vitor
  Guizilini, and Matthew~R. Walter.
\newblock Do you know where your camera is? {V}iew-invariant policy learning
  with camera conditioning.
\newblock In \emph{Proc. IEEE Int. Conf. Robot. Autom. (ICRA)}, 2026.

\bibitem[Lee et~al.(2025)Lee, Lee, and Lee]{lee2025vipila}
Jung~Min Lee, Dohyeok Lee, and Jungwoo Lee.
\newblock Viewpoint-invariant latent action learning from human video
  demonstrations.
\newblock In \emph{NeurIPS Workshop Spatial Vis. Lang. Embodied AI}, 2025.

\bibitem[Lee et~al.(2020)Lee, Tremblay, To, Cheng, Mosier, Kroemer, Fox, and
  Birchfield]{lee2020dream}
Timothy~E. Lee, Jonathan Tremblay, Thang To, Jia Cheng, Terry Mosier, Oliver
  Kroemer, Dieter Fox, and Stan Birchfield.
\newblock Camera-to-robot pose estimation from a single image.
\newblock In \emph{Proc. IEEE Int. Conf. Robot. Autom. (ICRA)}, 2020.

\bibitem[Li et~al.(2026)Li, Jiang, Qian, Zhao, Lu, Zhang, and Xu]{camvla2026}
Wenhao Li, Xueying Jiang, Quanhao Qian, Deli Zhao, Shijian Lu, Gongjie Zhang,
  and Ran Xu.
\newblock From fixed to free cameras: Calibration-free view-robust
  vision-language-action model.
\newblock arXiv:2607.05396, 2026.

\bibitem[Liu et~al.(2024)Liu, Yan, Zheng, Feng, Huang, and
  Ma]{liu2024robouniview}
Fanfan Liu, Feng Yan, Liming Zheng, Chengjian Feng, Yiyang Huang, and Lin Ma.
\newblock {RoboUniView}: Visual-language model with unified view representation
  for robotic manipulation.
\newblock arXiv:2406.18977, 2024.

\bibitem[Lu et~al.(2025)Lu, Liang, Xie, Richter, Lin, Liu, and
  Yip]{lu2024ctrnetx}
Jingpei Lu, Zekai Liang, Tristin Xie, Florian Richter, Shan Lin, Sainan Liu,
  and Michael~C. Yip.
\newblock {CtRNet-X}: Camera-to-robot pose estimation in real-world conditions
  using a single camera.
\newblock In \emph{Proc. IEEE Int. Conf. Robot. Autom. (ICRA)}, pp.\
  1914--1920, 2025.
\newblock \doi{10.1109/ICRA55743.2025.11128065}.

\bibitem[Mao et~al.(2025)Mao, Guan, Tang, Hu, Li, Yu, Mao, Sun, Liu, and
  Ju]{mao2025omnid}
Jilei Mao, Jiarui Guan, Yingjuan Tang, Qirui Hu, Zhihang Li, Junjie Yu, Yongjie
  Mao, Yunzhe Sun, Shuang Liu, and Xiaozhu Ju.
\newblock {OmniD}: Generalizable robot manipulation policy via image-based
  {BEV} representation.
\newblock arXiv:2508.11898, 2025.

\bibitem[Nair et~al.(2022)Nair, Rajeswaran, Kumar, Finn, and
  Gupta]{nair2022r3m}
Suraj Nair, Aravind Rajeswaran, Vikash Kumar, Chelsea Finn, and Abhinav Gupta.
\newblock {R3M}: A universal visual representation for robot manipulation.
\newblock In \emph{Proc. Conf. Robot Learn. (CoRL)}, 2022.

\bibitem[Oquab et~al.(2024)Oquab, Darcet, Moutakanni, et~al.]{oquab2024dinov2}
Maxime Oquab, Timothee Darcet, Theo Moutakanni, et~al.
\newblock {DINOv2}: Learning robust visual features without supervision.
\newblock \emph{Trans. Mach. Learn. Res.}, 2024.

\bibitem[Pumacay et~al.(2024)Pumacay, Singh, Duan, Krishna, Thomason, and
  Fox]{pumacay2024colosseum}
Wilbert Pumacay, Ishika Singh, Jiafei Duan, Ranjay Krishna, Jesse Thomason, and
  Dieter Fox.
\newblock {The Colosseum}: A benchmark for evaluating generalization for
  robotic manipulation.
\newblock In \emph{Proc. Robot.: Sci. Syst. (RSS)}, 2024.

\bibitem[Rohmer et~al.(2013)Rohmer, Singh, and Freese]{rohmer2013vrep}
Eric Rohmer, Surya P.~N. Singh, and Marc Freese.
\newblock {V-REP}: A versatile and scalable robot simulation framework.
\newblock In \emph{Proc. IEEE/RSJ Int. Conf. Intell. Robots Syst. (IROS)},
  2013.
\newblock \doi{10.1109/IROS.2013.6696520}.

\bibitem[Seo et~al.(2023)Seo, Kim, James, Lee, Shin, and Abbeel]{seo2023mvwm}
Younggyo Seo, Junsu Kim, Stephen James, Kimin Lee, Jinwoo Shin, and Pieter
  Abbeel.
\newblock Multi-view masked world models for visual robotic manipulation.
\newblock In \emph{Proc. Int. Conf. Mach. Learn. (ICML)}, 2023.

\bibitem[Shi et~al.(2025)Shi, Shi, Xu, Liu, Xi, and Chen]{shi2025nvspolicy}
Le~Shi, Yifei Shi, Xin Xu, Tenglong Liu, Junhua Xi, and Chengyuan Chen.
\newblock {NVSPolicy}: Adaptive novel-view synthesis for generalizable
  language-conditioned policy learning.
\newblock arXiv:2505.10359, 2025.

\bibitem[Shridhar et~al.(2022)Shridhar, Manuelli, and Fox]{shridhar2022peract}
Mohit Shridhar, Lucas Manuelli, and Dieter Fox.
\newblock {Perceiver-Actor}: A multi-task transformer for robotic manipulation.
\newblock In \emph{Proc. Conf. Robot Learn. (CoRL)}, 2022.

\bibitem[Tian et~al.(2024)Tian, Wulfe, Sargent, Liu, Zakharov, Guizilini, and
  Wu]{tian2024vista}
Stephen Tian, Blake Wulfe, Kyle Sargent, Katherine Liu, Sergey Zakharov, Vitor
  Guizilini, and Jiajun Wu.
\newblock View-invariant policy learning via zero-shot novel view synthesis.
\newblock In \emph{Proc. Conf. Robot Learn. (CoRL)}, 2024.

\bibitem[Tsagkas et~al.(2026)Tsagkas, Sochopoulos, Danier, Lu, and
  Mac~Aodha]{tsagkas2025temporal}
Nikolaos Tsagkas, Andreas Sochopoulos, Duolikun Danier, Chris~Xiaoxuan Lu, and
  Oisin Mac~Aodha.
\newblock The temporal trap: Entanglement in pre-trained visual representations
  for visuomotor policy learning.
\newblock In \emph{Proc. IEEE Int. Conf. Robot. Autom. (ICRA)}, pp.\
  8454--8461, 2026.
\newblock \doi{10.1109/ICRA57385.2026.11696856}.

\bibitem[Wang et~al.(2026)Wang, Jiang, He, et~al.]{wang2026mvista4d}
Jiaxu Wang, Yicheng Jiang, Tianlun He, et~al.
\newblock {MVISTA-4D}: View-consistent {4D} world model with test-time action
  inference for robotic manipulation.
\newblock In \emph{Proc. Int. Conf. Mach. Learn. (ICML)}, 2026.

\bibitem[Wilcox et~al.(2025)Wilcox, Ghanem, Moghani, Barroso, Joffe, and
  Garg]{wilcox2025adapt3r}
Albert Wilcox, Mohamed Ghanem, Masoud Moghani, Pierre Barroso, Benjamin Joffe,
  and Animesh Garg.
\newblock {Adapt3R}: Adaptive {3D} scene representation for domain transfer in
  imitation learning.
\newblock In \emph{Proc. Conf. Robot Learn. (CoRL)}, volume 305 of \emph{PMLR},
  pp.\  1486--1514, 2025.

\bibitem[Yan et~al.(2024)Yan, Wu, and Wang]{yan2024dnact}
Ge~Yan, Yueh-Hua Wu, and Xiaolong Wang.
\newblock {DNAct}: Diffusion guided multi-task {3D} policy learning.
\newblock arXiv:2403.04115, 2024.

\bibitem[Yang et~al.(2024)Yang, Kang, Huang, Zhao, Xu, Feng, and
  Zhao]{yang2024depthanythingv2}
Lihe Yang, Bingyi Kang, Zilong Huang, Zhen Zhao, Xiaogang Xu, Jiashi Feng, and
  Hengshuang Zhao.
\newblock {Depth Anything V2}.
\newblock In \emph{Adv. Neural Inf. Process. Syst.}, volume~37, 2024.

\bibitem[Yang et~al.(2023)Yang, Ze, and Xu]{yang2023movie}
Sizhe Yang, Yanjie Ze, and Huazhe Xu.
\newblock {MoVie}: Visual model-based policy adaptation for view
  generalization.
\newblock In \emph{Adv. Neural Inf. Process. Syst.}, 2023.

\bibitem[Zhou et~al.(2026)Zhou, Xue, Ye, Yuan, Zhao, and
  Jiang]{zhou2026volumedp}
Tianxing Zhou, Feiyang Xue, Zhangchen Ye, Tianyuan Yuan, Hang Zhao, and Tao
  Jiang.
\newblock {VolumeDP}: Modeling volumetric representation for manipulation
  policy learning.
\newblock In \emph{Proc. IEEE/RSJ Int. Conf. Intell. Robots Syst. (IROS)},
  2026.

\end{thebibliography}
\end{document}